%% file: main.tex
\pdfoutput=1
\documentclass[10pt,letterpaper]{article}

\usepackage[utf8]{inputenc}
\usepackage[T1]{fontenc}
\usepackage{lmodern}
\PassOptionsToPackage{numbers,sort&compress}{natbib}
\usepackage{preprint}
\usepackage{amsmath,amssymb,amsfonts}
\usepackage{graphicx,booktabs,enumitem,microtype}
\usepackage[colorlinks,allcolors=preprintlink,bookmarksnumbered]{hyperref}
\usepackage[capitalise,noabbrev,nameinlink]{cleveref}

\hypersetup{pdftitle={Clicking the Past: When Screen History Misdirects Computer-Use Agents},
            pdfauthor={Tianyu Ding, Jinxin Zhou, Luming Liang},pdflang={en}}
\title{Clicking the Past:\\When Screen History Misdirects Computer-Use Agents}
\runningtitle{Clicking the Past: When Screen History Misdirects Computer-Use Agents}

\author{Tianyu Ding\thanks{Correspondence to: \texttt{tianyuding@microsoft.com}.} \qquad Jinxin Zhou \qquad Luming Liang}
\affiliation{Microsoft}

\begin{document}
\setcounter{topnumber}{1}
\setcounter{footnote}{1}
\maketitle
\setcounter{footnote}{0}

\input{sec/0_abstract}

\begin{figure}[!ht]
\centering
\includegraphics[width=\linewidth]{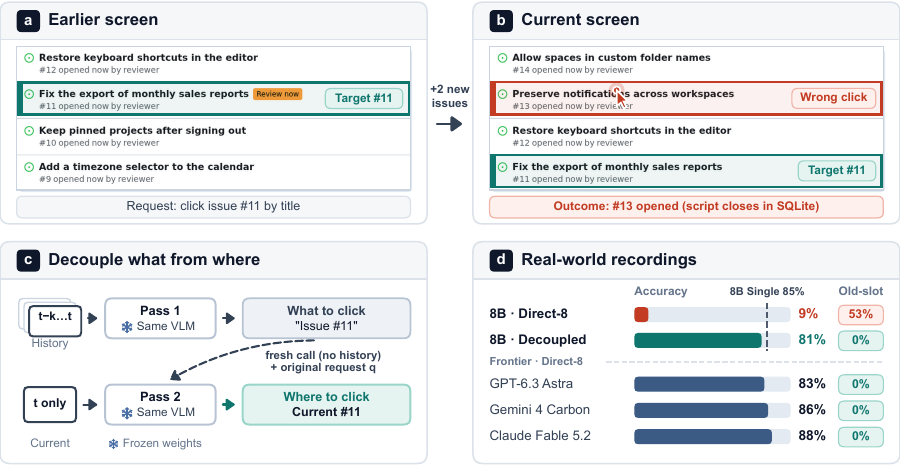}
\caption{\textbf{Clicking the past: failure mode, training-free principle, and real-world impact.} (\textbf{a},\,\textbf{b}) In live Gitea, two new issues shift target~\#11 down two rows (removing its ``Review now'' badge); after settling for 1.5\,s, Qwen3-VL-8B given eight-frame history clicks the old slot and opens~\#13, which a scripted step closes in SQLite. (\textbf{c}) We reuse the same frozen model across two fresh calls, decoupling \emph{what} to click (history) from \emph{where} to click (current frame alone). (\textbf{d}) On 167 real moving desktop recordings, history drops Qwen3-VL-8B from 85\% (Single, dashed) to 9\% (53\% old-slot), while decoupling restores 81\% with full history (0\% old-slot), approaching frontier models on eight-frame input (Direct-8).}
\label{fig:incident}
\end{figure}

\input{sec/1_intro}
\input{sec/2_related}
\input{sec/3_methodology}
\input{sec/4_experiments}
\input{sec/5_conclusion}

\begingroup
\interlinepenalty=10000
\setlength{\bibsep}{4pt plus 0.5pt}
\bibliographystyle{unsrt}
\bibliography{references}
\endgroup

\end{document}

%% file: sec/0_abstract.tex
\begin{abstract}
Computer-use agents (CUAs) are shifting from static screenshots to desktop video streams (e.g., OpenAI's Skydive).
We uncover \emph{clicking the past}: prepending screen history to the current frame pulls clicks toward where a moved target used to be.
Discarding history hides targets with vanished cues, yet across 3B--397B open-weight models, clicking the past persists on settled screens and misdirects clicks in live web apps.
On vanished cues, Qwen3-VL-8B names all 100 targets but hits only 2/100 current boxes.
Attention masking traces this interference primarily to prefill, where earlier visual keys contaminate current-screen states before decoding.
We propose \emph{Decoupled Grounding}: the same frozen model reads history to identify the target, then grounds the click on the current frame alone.
Across seven primary models on vanished cues, it lifts accuracy from 0--16\% to 90--97\% (zero losses in 700 pairs), and lifts 235B and 397B models from 13\% and 47\% to 100\%.
On 167 real moving recordings, history drops an 8B model from 85\% to 9\%; decoupling restores it to 81\% with full history (0\% old-slot), approaching GPT-6.3 Astra (83\%), Gemini~4 Carbon (86\%), and Claude Fable~5.2 (88\%) on eight frames.
Our findings establish a simple principle for video-stream CUAs: use screen history to decide what to click, and the current screen alone to decide where to click.
\end{abstract}

%% file: sec/1_intro.tex
\section{Introduction}
\label{sec:intro}

Computer-use agents (CUAs) are rapidly shifting from slow, turn-by-turn screenshot loops to continuous desktop video streams.
Recent streaming systems such as OpenAI's Skydive~\cite{openai2026skydive} highlight the promise of this shift, speeding up action response times by $17$--$26\times$ and multi-step desktop tasks by over $5\times$ while giving agents continuous awareness of unfolding screen events~\cite{dynamicgui,dynacu,nightwatch,screenspotE}.
Yet interactive software rarely holds still: incoming messages push rows downward, live dashboards reorder tables, and transient alerts appear and vanish before an action is issued.
Feeding recent screen history directly into a multimodal agent exposes a fundamental tension in graphical user interface (GUI) control: deciding \emph{what} to click often requires history, whereas deciding \emph{where} to click must trust only the current screen.

We uncover a systematic spatial failure in multi-frame GUI agents~\cite{ariaui,showui,history,memento} and streaming video models~\cite{videollmonline,streamingvlm} that we call \emph{clicking the past}: presenting earlier screenshots alongside the current frame pulls clicks toward where a moved target used to be, even on completely settled screens.
In \cref{fig:incident}a--b, two new issues shift target~\#11 down two rows in live Gitea; even after the page settles static for 1.5\,s, Qwen3-VL-8B~\cite{qwen3vl} given eight-frame history clicks the expired row and opens~\#13 instead, where a scripted close step closes~\#13 in SQLite.
Discarding history is not a general fix, because single-frame grounders~\cite{seeclick,uground,osatlas,screenspotpro} miss any target marked by a transient highlight or alert that has already vanished.
Even when the prompt explicitly names the target so the final screen alone suffices, prepending seven earlier frames drops accuracy by 43.5 to 97.5 percentage points (pp) across eight open-weight models spanning six architectures, whereas feeding eight copies of that same final screen retains 22 to 95\,pp more accuracy at the same token budget (near ceiling on Qwen3-VL and Kimi-VL), showing visual token load alone cannot explain the collapse.
Even when Qwen3-VL-8B names the exact target in its own reply on 100\% of vanished-cue histories, it clicks the current target only 2\% of the time, and scaling open models to 235B or 397B~\cite{qwen3vl,qwen35} fails to prevent the collapse.

Why does screen history corrupt grounding on a static screen?
Targeted causal interventions and attention-key masking across two model generations (Qwen3-VL~\cite{qwen3vl} and UI-TARS-1.5-7B~\cite{uitars,uitars15,qwen25vl}) localize the interference primarily to prefill rather than coordinate decoding: earlier visual keys contaminate current-frame visual and prompt tokens before generation begins.
Yet stage-level single-pass prefill masking fails when history identifies the target, as blocking earlier visual keys cuts off the vanished cue with stale coordinates.

This diagnosis yields a training-free principle: use screen history to decide \emph{what} to click, and the current screen alone to decide \emph{where} to click (\cref{fig:incident}c).
Our method, \emph{Decoupled Grounding}, reuses the same frozen model across two fresh calls: Pass~1 reads screen history solely to identify the requested element, and Pass~2 grounds the click on the current screenshot alone while retaining the original user prompt.
Across seven primary open models on vanished cues, Decoupled Grounding lifts accuracy from 0--16\% to 90--97\% with zero losses across 700 paired tests, and boosts 235B and 397B models from 13\% and 47\% to 100\% (64/64).
On 167 real moving desktop recordings~\cite{screenspotE}, history drops Qwen3-VL-8B from 85\% (Single) to 9\% (53\% old-slot), and decoupling restores 81\% with full history (0\% old-slot), approaching GPT-6.3 Astra~\cite{astra} (83\%), Gemini~4 Carbon~\cite{carbon} (86\%), and Claude Fable~5.2~\cite{fable} (88\%) on eight frames (\cref{fig:incident}d).
In unmodified live web apps, it restores Qwen3-VL-8B from 0/48 to 48/48 (0\% to 100\%) on settled tasks.
Our main contributions are:
\begin{itemize}[leftmargin=1.4em,itemsep=2.5pt,topsep=3pt,beginpenalty=10000]
\item \textbf{Uncovering \emph{clicking the past} across scales.} Across 3B to 397B open models spanning six architectures, we show that screen history pulls clicks onto expired locations even on settled screens, even when the model names the right target in the same reply.
\item \textbf{Localizing the cause to prefill interference.} Causal interventions and cross-generation attention-key masking trace this failure primarily to prefill contamination and show why stage-level single-pass masking fails when history identifies the target.
\item \textbf{Training-free decoupling and live validation.} \emph{Decoupled Grounding} removes stale-history errors without weight updates, lifting 235B and 397B accuracy to 100\%, recovering an 8B model from 9\% to 81\% on 167 real recordings with full history (approaching frontier flagships at 83--88\% on eight frames), and restoring settled live web actions (0\% to 100\%) while sharply improving autonomous multi-step execution.
\end{itemize}

%% file: sec/2_related.tex
\section{Related Work}
\label{sec:related}

\textbf{From single-frame grounding to history-aware agents.}
Static GUI benchmarks~\cite{seeclick,screenspotpro} measure localization from isolated screenshots, driving rapid gains among pure-vision grounders and action models such as CogAgent~\cite{cogagent}, UGround~\cite{uground}, OS-Atlas~\cite{osatlas}, OmniParser~\cite{omniparser}, Aguvis~\cite{aguvis}, UI-TARS~\cite{uitars,uitars15}, GUI-Actor~\cite{guiActor}, and GUI-Owl~\cite{owl}.
Moving to multi-step interactive environments~\cite{mind2web,visualwebarena,osworld,androidworld,igg}, compositional systems like Agent~S2~\cite{agentS} split planning and grounding across specialist modules, whereas recent end-to-end agents feed prior screenshots or action histories directly into one grounding model, including Aria-UI~\cite{ariaui}, ShowUI~\cite{showui}, History-Aware Reasoning~\cite{history}, and MementoGUI~\cite{memento}.
These designs assume that retaining visual history helps or at least does not harm pointing; unlike module-level planner--grounder splits, Decoupled Grounding reuses the \emph{same} frozen weights across two KV-cache-isolated calls to block spatial interference from history.

\textbf{Dynamic interfaces and streaming video models.}
Because real desktops change asynchronously while an agent observes and acts, recent benchmarks explicitly test inter-step UI motion~\cite{dynamicgui,dynacu,screenspotE}, complemented by systems for stale-screenshot verification~\cite{stale} and continuous proactive observation~\cite{nightwatch}.
In parallel, streaming video vision-language models advance online frame encoding, asynchronous perception--decision pipelines, and bounded KV-cache memory, including VideoLLM-online~\cite{videollmonline}, Flash-VStream~\cite{flashvstream}, LiveCC~\cite{livecc}, ReKV~\cite{rekv}, Dispider~\cite{dispider}, StreamingVLM~\cite{streamingvlm}, MOSS-VL~\cite{moss}, and MiniCPM-o~4.5~\cite{minicpm}.
Whereas these advances target responsiveness, capture delay, and online event awareness, we expose an orthogonal spatial failure that persists on settled screens with no further layout motion: when earlier frames share a forward pass with the current screen, expired coordinates hijack the click.

\textbf{Multi-image interference and mechanistic attention analysis.}
To trace why settled screens still suffer stale-location pull, we connect multi-frame grounding to positional failures in long-context text models~\cite{lostinmiddle,streamingllm}, multi-image VLM benchmarks~\cite{milebench,muirbench,visualhaystacks,locovqa}, and image-order bias~\cite{position}.
Unlike prior suites with unrelated distractor images, screen video presents temporally coherent views of the \emph{same} moving interface where earlier appearances of the target itself act as spatial distractors.
Building on causal tracing~\cite{rome,activationpatching} and VLM attention analyses covering visual attention drop-off~\cite{fastv}, prefill-versus-decode KV sparsity~\cite{vlcache}, visual attention sinks~\cite{visualattentionsink}, and localization heads~\cite{localizationheads}, we apply stage- and channel-specific masking across two generations to pinpoint prefill contamination and explain why stage-level single-pass masking fails on vanished cues.

%% file: sec/3_methodology.tex
\section{Clicking the Past: Diagnosis and Decoupled Grounding}
\label{sec:methodology}

\subsection{Controlled Benchmark and Multi-Frame Collapse}
\label{sec:phenomenon}

We record 300 lossless $1280 \times 800$ Chromium sequences across 20 interactive interface views (16 original local layouts contributing 236 sequences, plus two IGG~\cite{igg} and two DynaCU~\cite{dynacu} views contributing 32 sequences each), capturing eight chronological frames per sequence at 2\,Hz.
In every sequence, the target control moves before frame~8 via item insertion, scrolling, row reordering, or sliding, and rests completely static on the final screen (each annotated final box verified clickable in Chromium).
Each prediction is scored against frame~8: landing inside the current target box counts as correct (crediting the current box on overlap), missing it while landing inside any earlier target box counts as an \emph{old-slot error}, and unparseable replies remain in the denominator as misses.
Every multi-frame prompt states ``Screenshots are in chronological order.\ Click its CURRENT position in the FINAL image,'' requesting one 0--1000 $[x,y]$ point (or native action/pixel/box format for UI-TARS, Kimi-VL, Molmo2, InternVL3, and GUI-Actor), strictly parsed.

The 300 sequences form two complementary tracks with separate denominators:
\begin{itemize}[leftmargin=1.4em,itemsep=1.5pt,topsep=2pt]
\item \textbf{Track~1: Named targets ($n=200$).} The prompt explicitly names the target. Because the final screenshot alone uniquely identifies it, earlier frames add zero required task information; comparing eight-frame history against eight copies of frame~8 separates spatial history interference from visual token load.
\item \textbf{Track~2: Vanished cues ($n=100$).} The prompt targets whichever of four non-overlapping controls briefly flashed an \emph{Urgent} badge during frames~1--4 before the badge disappeared and the controls moved. In 25 balanced quartets sharing the same prompt and frames~5--8, any deterministic single-frame model outputs one click per quartet and is capped at 25/100 (25\%).
\end{itemize}

\textbf{Models and baselines.}
We evaluate eight local open models (4B--11B dense plus 16B-total/2.8B-active MoE Kimi-VL-A3B) spanning six architectures under frozen weights and greedy decoding, plus MiniCPM-o~4.5 as a lower-baseline reference (\cref{tab:tracks}); a 3B adapter (GUI-Actor-3B), 235B/397B open models, and proprietary models follow in \cref{sec:experiments}.
All baselines click the same final screenshot, varying only how earlier frames enter.
For reference, \cref{tab:tracks} includes a two-call \emph{Name-only} baseline (Pass~1 predicts the target name from frames~1--8; Pass~2 clicks it on frame~8 alone without the original prompt), whereas full \emph{Decoupled Grounding} retains the prompt in Pass~2 (\cref{sec:method,sec:exp_controlled}).

\input{tables/tracks}

\textbf{Prepending history collapses grounding across every tested architecture.}
On Track~1 (\cref{tab:tracks}), Direct-8 loses 87 to 195 of 200 hits (43.5--97.5\,pp) relative to Single on the same final screenshot, and 44 to 190 hits (22--95\,pp) relative to Final~$\times 8$ at the identical eight-image token budget.
Qwen3-VL-8B plunges from 197/200 (Single) to 2/200 (Direct-8) with zero invalid replies, landing 184/200 clicks inside earlier target boxes, whereas Final~$\times 8$ preserves 192/200.
The same collapse replicates across every independent non-Qwen backbone, including Kimi-VL (200 and 198/200 down to 45/200, 147 old-slot), Molmo2 (190 to 24/200), and InternVL3 (188 to 95/200), as well as Qwen3-backed MiniCPM-o~4.5 (125 to 2/200).

\textbf{Agents know \emph{what} to click while pointing to the past.}
Track~2 exposes why agents cannot simply discard history (\cref{tab:tracks}): Single scores only 11--16/100 across the eight local models, well below the 25/100 deterministic ceiling.
Feeding all eight frames in one pass stays below that ceiling and drops further on seven of eight models (Direct-8 scores 0--16/100, with InternVL3 edging from 14 to 16/100), sending 56--90 predictions per 100 into expired target boxes.
Single-pass input controls (not shown in \cref{tab:tracks}) also fail to recover Track~2 reliably: interleaving multi-turn \emph{Wait} messages scores 0--23/100, timestamps and native video packing fail alike, and shrinking frames~1--7 to half-resolution thumbnails in one pass stays inconsistent (Thumb-Direct: GUI-Owl 61/100, 8B 15/100, UI-TARS 0/100; repeating frame~8 to match two-pass tokens leaves 8B at 16/100).
Most strikingly, when prompted to output the target name on line~1 and click coordinates on line~2 in one reply (\emph{Joint}, \cref{tab:tracks}), all seven free-format models name the exact target on 62--100/100 histories while hitting only 0--18/100 current boxes.
Qwen3-VL-8B writes 100/100 exact titles yet hits only 2/100 current boxes (29 old-slot clicks and 69 valid points falling outside both current and old boxes); MOSS scores 89/8 (51 exact-name old-slot clicks, 18 invalid four-coordinate replies), MiniCPM-o~4.5 scores 98/0, and action-template models (UI-TARS, Kimi-VL) emit no standalone names and hit 1 and 9/100.
History preserves \emph{what} to click while corrupting \emph{where} to click.

\subsection{Causal Localization to Prefill Interference}
\label{sec:prefill}

Error clustering in old boxes shows \emph{what} goes wrong, not \emph{where} stale coordinates enter computation.
Two controlled diagnostics first rule out layout coincidence and first-frame primacy as sole explanations.
Shifting a brief earlier cue across four placeholder tiles while holding target identity and the final screen fixed (192 dynamic histories) still pulls Direct-8 clicks toward whichever tile held the cue ($+7.8$ to $+53.6$\,pp net bias), whereas passing each predicted name to a fresh current-frame call reaches 192/192 on 8B, 4B, and GUI-Owl.
Likewise, moving a single stale frame from slot~7 to slot~1 amplifies errors on six of seven tested models (e.g., 189 down to 14/200 on 8B), yet InternVL3 stays nearly invariant (135 to 132/200) and middle-frame cues still pull clicks when frame~1 carries no cue, ruling out first-frame primacy alone.

\begin{figure}[!t]
\centering
\includegraphics[width=\linewidth]{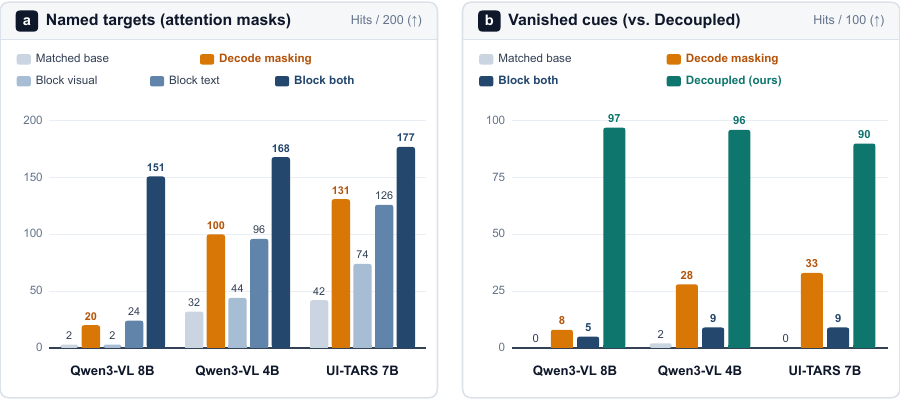}
\caption{\textbf{White-box attention masking localizes interference to prefill and motivates Decoupled Grounding.} (\textbf{a}) Track~1 (hits / 200): unmasked \emph{Matched base} (4B forced-bracket 32/200 vs.\ 31/200 in \cref{tab:tracks}), \emph{Decode masking} during coordinate generation, and prefill masks blocking frames~1--7 from frame-8 visual queries (\emph{Block visual}), post-image prompt queries (\emph{Block text}), or both (\emph{Block both}). (\textbf{b}) Track~2 (hits / 100): once history identifies the target, single-pass \emph{Block both} loses its lead over \emph{Decode masking}, whereas \emph{Decoupled Grounding} (\cref{sec:method}) restores 90--97/100.}
\label{fig:interventions}
\end{figure}

\textbf{Stale coordinates contaminate prefill before decoding begins.}
To pinpoint \emph{when} stale coordinates enter computation, we mask scaled dot-product attention across all language layers of frozen checkpoints while keeping all eight images, positions, and KV indices unchanged, blocking visual placeholder keys from frames~1--7 for chosen query groups with zero unparseable replies across all settings (\cref{fig:interventions}a).
Blocking earlier visual keys only while generating coordinate tokens (\emph{Decode masking}) yields only partial Track~1 recovery, raising Qwen3-VL-8B from 2 to 20/200, 4B from 32 to 100/200, and UI-TARS-1.5-7B from 42 to 131/200, because stale locations have already contaminated current-screen representations during prefill.
Prefill masking in Qwen3-VL exposes two redundant leakage channels: blocking only current-frame visual queries (\emph{Block visual}) or only post-image prompt queries (\emph{Block text}) leaves 8B collapsed at 2 and 24/200 (4B at 44 and 96/200), whereas blocking both jointly (\emph{Block both}) jumps to 151/200 on 8B ($+63.5$\,pp super-additive interaction) and 168/200 on 4B ($+30.0$\,pp).
Replicating all five conditions on UI-TARS-1.5-7B (a Qwen2.5-VL model without Qwen3-VL's multi-layer DeepStack fusion, verified bit-identical on 300/300 unmasked runs) confirms prefill dominance across model generations, with \emph{Block both} reaching 177/200 ($+23.0$\,pp above \emph{Decode masking}, though its $+9.5$\,pp channel interaction spans zero).
Because incremental KV-cache streaming in causal Transformers exposes current-frame and prompt queries to the same cached historical visual keys, online video-stream CUAs risk this prefill contamination unless history is isolated or trained out.

\textbf{Why stage-level single-pass masking falls short.}
If \emph{Block both} recovers Track~1, why not simply mask earlier visual keys inside one forward pass?
Track~2 vanished cues expose the structural catch (\cref{fig:interventions}b): once history is needed to identify which element the user meant, \emph{Block both} loses its lead over \emph{Decode masking}, falling from 28 to 9/100 on 4B and from 33 to 9/100 on UI-TARS while leaving 8B collapsed at 5 versus 8/100.
Earlier visual keys carry \emph{both} target identity and expired positions into the same prefill pass, so blanket stage-level masking cannot separate them (8B still lands 68/100 old-slot clicks under \emph{Block both}).
Resolving both demands without retraining or head-level intervention is cleanly achieved by separating the two roles across two fresh calls, lifting Track~2 accuracy to 97, 96, and 90/100 (\cref{fig:interventions}b).

\subsection{Solution: Decoupled Grounding}
\label{sec:method}

To isolate current-frame grounding from stale prefill keys without retraining, we follow one principle: \emph{use screen history to decide what to click, and the current screen alone to decide where to click} (\cref{fig:incident}c).

\textbf{Two-pass inference on frozen weights.}
\emph{Decoupled Grounding} reuses the exact same frozen multimodal model $f_\theta$ across two fresh, KV-cache-isolated calls given screen history $\mathcal{H} = (I_1, \dots, I_t)$ and instruction $q$, varying only the visual context ($\mathcal{H}$ vs.\ $I_t$) and short role prompt ($p_{\mathrm{id}}$ vs.\ $p_{\mathrm{loc}}$):
\begin{enumerate}[leftmargin=1.5em,itemsep=1.5pt,topsep=2pt]
\item \textbf{Pass~1 (Temporal identification).} The model inspects screen history $\mathcal{H}$ and instruction $q$ solely to emit a concise, stable target identifier $\hat{z} = f_\theta(\mathcal{H}, q; p_{\mathrm{id}})$ (prompted to return only the item's visible stable text, or a brief visual description when labels repeat, without coordinates).
\item \textbf{Pass~2 (Current-frame grounding).} In a fresh call seeing \emph{only} the latest screenshot $I_t$, the model predicts click coordinates $(x, y) = f_\theta(I_t, q, \hat{z}; p_{\mathrm{loc}})$ by appending $\hat{z}$ as a ``Candidate from the earlier screenshots'' to $q$ and instructing the model to follow $q$ on any conflict.
\end{enumerate}
Because Pass~2 receives zero historical frames, stale visual keys never enter its prefill pass, while retaining $q$ preserves task constraints that a short identifier can drop (for example, in Gridly, Pass~1 sometimes emits a stage label such as ``Pipeline'' instead of the account name, and retaining $q$ lets Pass~2 recover the right row).
Moreover, decoupling leaves weights and attention masks untouched across architectures and scales; because Pass~1 needs only coarse target identification rather than pixel-exact pointing, earlier Pass~1 frames can be downscaled to thumbnails while reserving full resolution for Pass~2.

%% file: tables/tracks.tex
\begin{table}[!t]
\centering
\caption{Controlled benchmark accuracy (counts out of $n=200$ or $n=100$). \emph{Single}: frame~8 only; \emph{Direct-8}: frames~1--8 in one call (\emph{Old}: Direct-8 clicks in earlier target boxes; \emph{Inv.}: unparseable replies); \emph{Final$\times$8}: eight copies of frame~8; \emph{Joint}: exact target name / current hit in one reply ($^*$action-template format gives 0/100 exact standalone names; clicks still scored); \emph{Name-only}: fresh frame~8 with predicted name alone. Bottom row: lower-baseline reference.}
\label{tab:tracks}
\vspace{4pt}
\footnotesize
\setlength{\tabcolsep}{2.2pt}
\renewcommand{\arraystretch}{1.15}
\begin{tabular*}{\linewidth}{@{\extracolsep{\fill}}lrrrrrrrrrrrr@{}}
\toprule
 & \multicolumn{6}{c}{Track 1: Named targets ($n=200$)} & \multicolumn{6}{c}{Track 2: Vanished cues ($n=100$)} \\
\cmidrule(lr){2-7}\cmidrule(l){8-13}
Model & Single & Direct-8 & Final$\times$8 & Old & Inv. & Name-only & Single & Direct-8 & Old & Inv. & Joint & Name-only \\
\midrule
Qwen3-VL-8B~\cite{qwen3vl} & 197 & 2 & 192 & 184 & 0 & 197 & 16 & 0 & 90 & 0 & 100/2 & 96 \\
Qwen3-VL-4B~\cite{qwen3vl} & 196 & 31 & 187 & 152 & 0 & 196 & 11 & 2 & 89 & 0 & 99/6 & 98 \\
GUI-Owl 4B~\cite{owl} & 199 & 112 & 190 & 71 & 0 & 199 & 15 & 12 & 76 & 0 & 96/18 & 99 \\
UI-TARS 7B~\cite{uitars15} & 200 & 42 & 170 & 114 & 0 & 138 & 12 & 0 & 75 & 0 & 0$^*$/1 & 92 \\
MOSS (images)~\cite{moss} & 185 & 58 & 168 & 87 & 10 & 185 & 11 & 3 & 56 & 4 & 89/8 & 78 \\
Molmo2-O-7B~\cite{molmo2} & 190 & 24 & 166 & 142 & 6 & 180 & 15 & 3 & 63 & 6 & 69/6 & 94 \\
Kimi-VL-A3B~\cite{kimi} & 200 & 45 & 198 & 147 & 0 & 76 & 15 & 3 & 82 & 0 & 0$^*$/9 & 92 \\
InternVL3-9B~\cite{internvl} & 188 & 95 & 139 & 46 & 23 & 188 & 14 & 16 & 60 & 0 & 62/1 & 93 \\
\midrule
MiniCPM-o-4.5~\cite{minicpm} & 125 & 2 & 88 & 65 & 0 & 125 & 4 & 0 & 3 & 2 & 98/0 & 56 \\
\bottomrule
\end{tabular*}
\end{table}

%% file: sec/4_experiments.tex
\section{Experiments}
\label{sec:experiments}

\subsection{Controlled Moving Interfaces and Handoff Ablations}
\label{sec:exp_controlled}

\begin{figure}[!t]
\centering
\includegraphics[width=\linewidth]{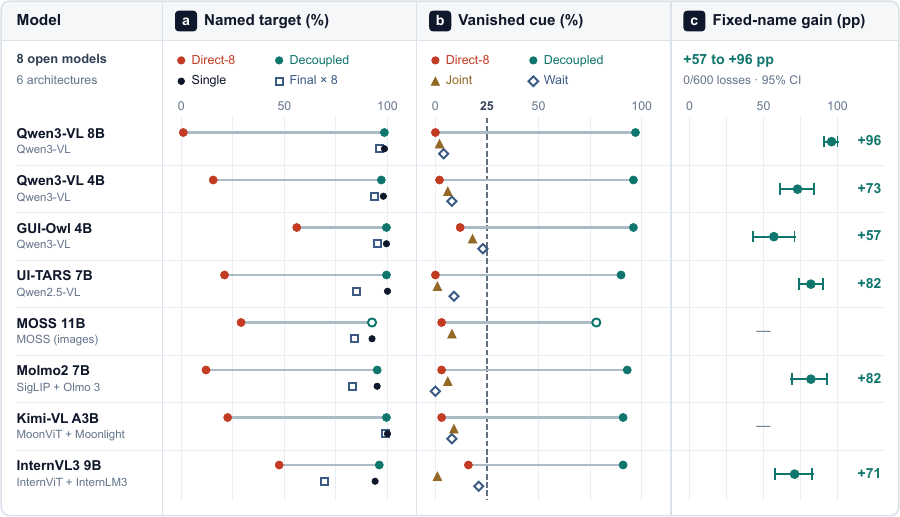}
\caption{\textbf{Decoupled Grounding restores accuracy across architectures.} Eight open models across six families on 200 named targets (\textbf{a}) and 100 vanished-cue histories (\textbf{b}; dashed line: 25\% deterministic single-frame ceiling); open circles on MOSS mark name-only Pass~2 (\emph{Wait} not run on MOSS). (\textbf{c}) Holding each model's Pass~1 identifier fixed on Track~2 and stripping frames~1--7 (\emph{Fixed-C} minus \emph{Fixed-8}; 25-quartet bootstrap 95\% CIs; dashes: MOSS/Kimi not run) adds $+57$ to $+96$\,pp with zero losses across 600 paired requests.}
\label{fig:tracks}
\end{figure}

\textbf{Cross-architecture recovery and prompt retention.}
Separating temporal identification from single-frame pointing resolves clicking the past across every tested architecture without weight updates (\cref{fig:tracks}).
On Track~2 vanished cues, Decoupled Grounding lifts accuracy from 0--16\% under Direct-8 to \textbf{90--97\%} and cuts old-slot errors to 0--2/100 across all seven primary models (five families; $+75$ to $+97$\,pp; 618 gains, zero losses in 700 paired tests; \cref{fig:tracks}b), while MOSS reaches 78/100 under \emph{Name-only} and the custom multi-image adapter GUI-Actor-3B~\cite{guiActor} rises from 0 to 199/200 on Track~1 and from 1 to 72/100 on Track~2.
On Track~1, decoupling recovers Direct-8's 1--56\% collapse (2--112/200) to \textbf{95--99.5\%} (190--199/200), matching aggregate Single accuracy across the seven primary models at 1,370/1,400 each (7 gains, 7 losses; \cref{fig:tracks}a).
Ablating prompt retention (\emph{Name-only} in \cref{tab:tracks}) confirms why Pass~2 keeps $q$: dropping $q$ still scores 92--99/100 on Track~2 cues (edging full decoupling by 1--3 hits on six models), yet cuts Track~1 accuracy to 76/200 on Kimi-VL and 138/200 on UI-TARS, whereas retaining $q$ lifts both to 199/200.

\textbf{Isolating the effect of removing historical frames.}
To separate removing historical frames from Pass~1 wording, we hold each model's exact uncorrected Pass~1 identifier and pointing prompt identical while varying only whether Pass~2 sees all eight frames (\emph{Fixed-8}) or the current frame alone (\emph{Fixed-C}; \cref{fig:tracks}c).
Stripping frames~1--7 alone adds \textbf{$+57$ to $+96$\,pp} across six models from four families (461 gains, zero losses across 600 paired requests).
Decoupling also unlocks asymmetric resolution allocation: under \emph{Name-only} handoff, shrinking frames~1--7 in Pass~1 to half-resolution thumbnails keeps Track~2 accuracy within $-2$ to $+11$ hits of full resolution on nine of ten models (8B and UI-TARS reach 97/100 vs.\ 16 and 0/100 for token-matched single-pass thumbnails [\emph{Thumb-Total}, repeating frame~8]; only Kimi-VL drops, from 92 to 84/100).
On Track~2, this cuts local two-pass median latency 18--65\% \emph{below} full-resolution single-pass Direct-8 across all ten models (e.g., 1,001 to 600\,ms on 8B and 6,988 to 3,203\,ms on UI-TARS); in settled live browser trials, local 4B drops from 2,373 to 1,523\,ms and SSH-relayed 8B from 1,280 to 1,222\,ms.

\textbf{Visual handoff without unique text labels.}
When controls lack unique text labels, decoupling still works via visual rather than text handoff.
Across 96 dynamic histories without unique titles (repeated labels, unlabeled graphics, and scale, style, or occlusion shifts), a label-free pixel-difference selector picks the highlighted frame on 96/96 cases and Pass~1 describes only that frame, reaching 93--95/96 on 8B, 4B, and GUI-Owl; a model-free CPU pixel-difference and normalized cross-correlation matcher solves \textbf{96/96} in 349\,ms median.

\subsection{Natural Desktop Recordings and Model Scale}
\label{sec:exp_recordings}

\begin{figure}[!t]
\centering
\includegraphics[width=\linewidth]{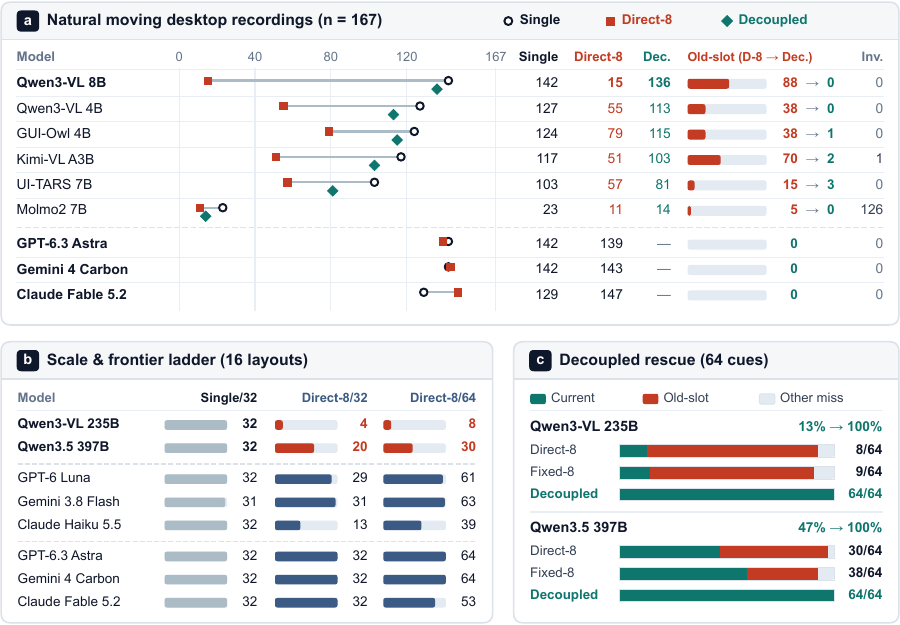}
\caption{\textbf{Natural desktop recordings confirm the collapse, and scale alone does not prevent it.} (\textbf{a}) Nine models on 167 held-out moving SS-E clips (shards 5--99): Direct-8 incurs 5--88 old-slot errors per open model, Decoupled cuts them to 0--3 (D-8 $\to$ Dec.; \emph{Inv.} counts Direct-8 invalids; Molmo2 has 143 Decoupled invalids), and all three flagships record 0/167. (\textbf{b}) Eight hosted models on 16 layouts (32 named, 64 cues). (\textbf{c}) On the 64 cues, Decoupled Grounding lifts 235B and 397B from Direct-8 (8/64, 30/64) and \emph{Fixed-8} (9/64, 38/64) to 64/64 (100\%, zero old-slot).}
\label{fig:comparison}
\end{figure}

\textbf{Held-out screening on ScreenSpot-Efficiency.}
To test natural desktop videos outside our harness, we evaluate ScreenSpot-Efficiency (SS-E)~\cite{screenspotE} using the last frame at or before each clip's mean expert timestamp plus seven prior frames, scoring recorded target geometry rather than live clicks.
Keeping exploratory shards 0--4 separate from held-out shards 5--99 (used earlier only for unrelated timing audits, never for tuning or filtering), we trace each final-frame target box backward into frames 2--4\,s earlier via bidirectional template correlation ($r \ge 0.82$), flagging clips with displacement $\ge 1$ target width or height and removing connected duplicate components touching shards 0--4. Screening yields \textbf{167 moving clips} (774 earlier boxes) and \textbf{220 stationary controls} (156/167 and 202/220 visually verified, keeping all clips in both denominators).

\textbf{Open-model collapse, frontier contrast, and decoupled recovery.}
On the 167 moving recordings (\cref{fig:comparison}a), every open model drops under Direct-8 relative to Single and Final~$\times 8$, with video- and component-weighted 95\% intervals staying strictly negative on five of six models (Molmo2 incurs 126 format-invalid replies).
Qwen3-VL-8B ties GPT-6.3 Astra and Gemini~4 Carbon on Single at 142/167 (85\%) and holds 135/167 under Final~$\times 8$, yet plunges under Direct-8 to \textbf{15/167 (9\%)} with 88/167 (53\%) old-slot errors, while Kimi-VL falls from 117 (114 Final~$\times 8$) to 51/167 (70 old-slot).
In contrast, Astra (139/167), Carbon (143/167), and Claude Fable~5.2 (147/167, up from 129/167 on Single where 27 replies added prose) each record \textbf{0/167} old-slot errors.
Because SS-E instructions already identify the final-frame target, Single acts as a no-history reference; Decoupled Grounding retains full history while restoring 8B to \textbf{136/167 (81\%)} with zero old-slot errors (vs.\ 116/167 \emph{Name-only}) and Kimi-VL to 103/167, cutting old-slot errors to 0--3 across all six open models (gaps to Single stem from minor Pass~1 noise and 13 Kimi-VL token-cap invalids).
On the 220 stationary controls, Direct-8 drops 8B from 183 (Single) to 146/220 and \emph{Name-only} cuts it to 112/220, whereas full Decoupled Grounding preserves \textbf{178/220} and stays within 3--4 hits of Single on 4B (167 vs.\ 170) and GUI-Owl (169 vs.\ 173), while Kimi-VL and UI-TARS trail Single by 21 hits each (Molmo2 stays format-limited).

\textbf{Scaling open models to 235B and 397B does not eliminate the failure.}
On the 16 original local layouts (32 named targets, 64 vanished cues; \cref{fig:comparison}b), massive scale fails despite spotless 32/32 Single and Final~$\times 8$ accuracy: Qwen3-VL-235B~\cite{qwen3vl} drops under Direct-8 to 4/32 named (21 old-slot) and 8/64 cues (51 old-slot), and Qwen3.5-397B~\cite{qwen35} drops to 20/32 (12 old-slot) and 30/64 (32 old-slot).
Astra, Carbon, GPT-6 Luna~\cite{luna}, and Gemini~3.8 Flash~\cite{flash} remain robust (Astra and Carbon hit 32/32 and 64/64), while Claude Fable~5.2 scores 32/32 and 53/64 (1 old-slot; 10 prose-prefixed replies land inside current boxes) and Claude Haiku~5.5~\cite{haiku} drops to 13/32 and 39/64 mainly through format-invalid replies rather than old-slot pull.
Crucially, both 235B and 397B name all 64/64 cue targets accurately in Pass~1.
Full Decoupled Grounding (retaining $q$ on frame~8 alone; \cref{fig:comparison}c) lifts them from 13\% (8/64) and 47\% (30/64) under Direct-8 to \textbf{100\% (64/64)} with zero old-slot errors and zero invalid replies, matching Astra and Carbon without training.
Holding those exact Pass~1 names fixed (without $q$) while retaining frames~1--7 (\emph{Fixed-8}) leaves them at 14\% (9/64) and 59\% (38/64), whereas stripping frames~1--7 (\emph{Fixed-C}) matches full decoupling at 64/64 each.

\subsection{Live Web Applications and Autonomous Multi-Step Execution}
\label{sec:exp_live}

\textbf{Settled live actions and timing controls.}
Dispatching real Chromium clicks into unmodified local Gitea~1.23.8 (SQLite) plus IGG~\cite{igg} Discord and Gridly confirms that clicking the past causes real application errors.
On 40 settled named tasks, Qwen3-VL-8B drops from 40/40 (Single) to \textbf{0/40} under Direct-8 (39 wrong objects, 34 at old positions) and Kimi-VL drops from 37 to 8/40 (23 old-slot); across all 48 settled tasks (adding eight vanished-label Gitea tasks), 8B Direct-8 scores 0/48 (47 wrong objects, 42 at old positions) and native 2\,Hz video hits only 10/48.
Decoupled Grounding restores both 8B and GUI-Owl to \textbf{48/48 (100\%)} with zero old-slot errors, lifts Kimi-VL to 37/48, and scores \textbf{24/24} on 8B (10/24 on Kimi-VL) across an expanded 24-title Gitea memory suite.
Gridly's multi-column table confirms why Pass~2 keeps $q$: \emph{Name-only} collapses 4B to 1/16 and GUI-Owl to 3/16 when Pass~1 omits the account name, whereas retaining $q$ restores 15/16 and 16/16 with zero regressions against Single across Qwen3-VL.
On 48 changing-clock tasks (one post-submission shift), 8B \emph{Name-only} decoupling (46/48) matches time-matched \emph{Late-Single} on named tasks (38/40) and wins all $+8$ extra gains on vanished labels (Kimi-VL: 35 vs.\ 34/48).

\begin{figure}[!t]
\centering
\includegraphics[width=\linewidth]{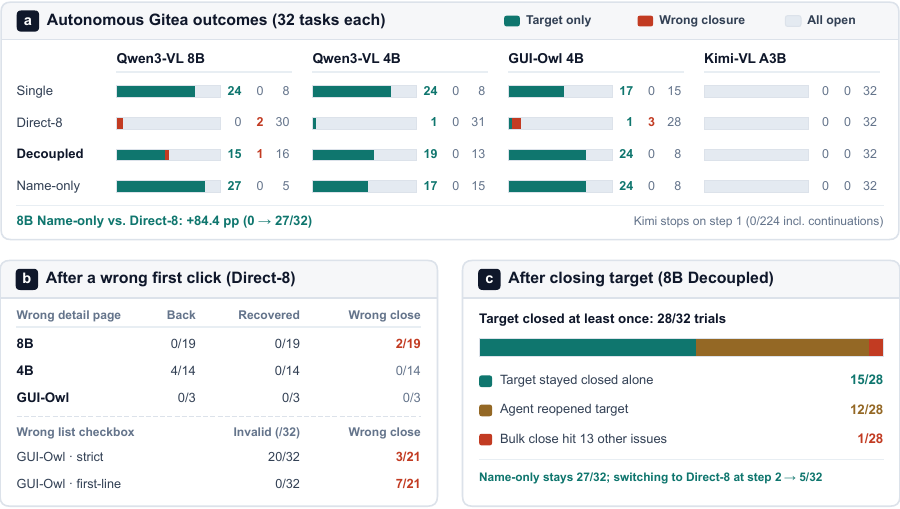}
\caption{\textbf{Autonomous five-step Gitea execution exposes low self-recovery and a static-prompt reopening hazard.} (\textbf{a}) SQLite outcomes on 32 tasks/policy (no scripted closures; Kimi-VL issues \texttt{done} on step~1 across all policies and continuations, 0/224 actions). (\textbf{b}) Recovery after a wrong Direct-8 click: 8B calls \texttt{back} 0/19 times (2 wrong closures); GUI-Owl compares strict vs.\ first-line parsing on 21 wrong-checkbox trials. (\textbf{c}) Of 28 8B Decoupled closures, re-sending the static prompt leaves 15/32 target-only finishes (12 reopenings, 1 bulk close of 13 issues); Name-only holds 27/32 (Direct-8 at step~2: 5/32).}
\label{fig:autonomous}
\end{figure}

\textbf{Autonomous five-step loops and state-verification boundaries.}
Removing scripted closures, we run autonomous five-step trajectories ($\{\texttt{click}, \texttt{back}, \texttt{done}\}$) on 32 Gitea tasks verified via post-shutdown SQLite extracts (\cref{fig:autonomous}): Direct-8 emits one action per step from the latest eight frames and step log, whereas decoupled policies have Pass~1 choose \texttt{back}, \texttt{done}, or a target description and run Pass~2 on the fresh screenshot alone only when clicking.
Under Direct-8, target-only closures collapse to \textbf{0/32 (8B)}, \textbf{1/32 (4B)}, and \textbf{1/32 (GUI-Owl)} (vs.\ 24, 24, and 17/32 under Single), while Kimi-VL stops on step~1 across all policies (0/224 including continuations).
Agents rarely recover from a stale first click (\cref{fig:autonomous}b): after 19 old-slot openings, 8B presses \texttt{back} \textbf{0/19} times and persists 2 wrong SQLite closures (reopenable); 4B recovers 0/14 wrong openings; and GUI-Owl writes 3/21 wrong batch closures after selecting an old checkbox under strict parsing (20/32 invalid overall), rising to 7/21 under post hoc first-line parsing (0/32 invalid, with rerun session variance).
Decoupling lifts 4B to 19/32 and GUI-Owl to 24/32 with zero wrong writes, while on 8B \emph{Name-only} reaches \textbf{27/32 (84\%)} target-only closures with zero wrong writes (falling to 5/32 if switched to Direct-8 at step~2; \cref{fig:autonomous}a,c).
Full Decoupled Grounding closes the target in 28/32 trials yet exposes a key multi-step boundary: re-sending the static ``close issue'' prompt after closing causes Pass~1 to keep requesting closure and Pass~2 to toggle \texttt{Reopen} in 12/28 trials (plus 1 bulk close of 13 non-target issues, leaving \textbf{15/32} target-only finishes).
Separately, 256 autonomous Gridly trials confirm that stock menus dismiss without persisting edits (0/256), underscoring why live multi-step benchmarks must audit persisted state.

%% file: sec/5_conclusion.tex
\section{Discussion and Conclusion}
\label{sec:conclusion}

We uncovered \emph{clicking the past}, where prepending screen history pulls clicks toward displaced targets' old positions even on settled screens across open models up to 397B.
Attention-key masking localized this interference primarily to prefill contamination across two model generations and explained why stage-level single-pass masking breaks once history identifies the target, motivating \emph{Decoupled Grounding}: use screen history to decide \emph{what} to click, and the current screen alone to decide \emph{where} to click.
Across controlled benchmarks, 167 real recordings, and live web apps, decoupling cuts old-slot errors to 0--3 on real recordings (0/167 on 8B) and 0--2 on vanished cues without retraining while highlighting two rules: retain prompt constraints across handoffs (using visual descriptions or CPU matching for identical labels) and verify post-action state before repeating static prompts.

\textbf{Limitations and outlook.}
Our study tests discrete 2\,Hz frames (plus Qwen3-VL's video packer) on open weights and public APIs across settled or single-shift screens rather than continuous unscripted motion; closed streaming agents such as OpenAI's Skydive may use proprietary streaming architectures, memory policies, or video-codec pipelines whose internals and compression artifacts we cannot inspect.
Full-resolution decoupling adds one single-frame call, though downscaling Pass~1 history to thumbnails cuts local two-pass latency below full-resolution Direct-8 (by 18--65\% on Track~2), whereas hosted APIs still incur a second round-trip.
Even so, past frames remain essential for remembering \emph{which} element the user meant after they stop showing \emph{where} to click; decoupling provides a training-free safeguard today and a clear post-training target for streaming CUAs.

%% file: references.bib
@misc{openai2026skydive,
  author = {{OpenAI}},
  title = {Meet {Skydive}},
  year = {2026},
  month = dec,
  day = {14},
  howpublished = {\url{https://openai.com/index/meet-skydive/}},
  url = {https://openai.com/index/meet-skydive/}
}

@misc{seeclick,
  author = {Kanzhi Cheng and Qiushi Sun and Yougang Chu and others},
  title = {{SeeClick: Harnessing GUI Grounding for Advanced Visual GUI Agents}},
  year = {2024},
  howpublished = {\href{https://arxiv.org/abs/2401.10935}{arXiv:2401.10935}},
  eprint = {2401.10935},
  archivePrefix = {arXiv},
  primaryClass = {cs.HC},
  url = {https://arxiv.org/abs/2401.10935}
}

@misc{guiActor,
  author = {Qianhui Wu and Kanzhi Cheng and Rui Yang and others},
  title = {{GUI-Actor: Coordinate-Free Visual Grounding for GUI Agents}},
  year = {2025},
  howpublished = {\href{https://arxiv.org/abs/2506.03143}{arXiv:2506.03143}},
  eprint = {2506.03143},
  archivePrefix = {arXiv},
  primaryClass = {cs.CL},
  url = {https://arxiv.org/abs/2506.03143}
}

@misc{dynacu,
  author = {Bojie Li and Noah Shi},
  title = {{Agent-Computer Observation Interfaces Enable Dynamic Computer Use}},
  year = {2026},
  howpublished = {\href{https://arxiv.org/abs/2606.29472}{arXiv:2606.29472}},
  eprint = {2606.29472},
  archivePrefix = {arXiv},
  primaryClass = {cs.AI},
  url = {https://arxiv.org/abs/2606.29472}
}

@misc{screenspotE,
  author = {Chenhao Dang and Jiahe Song and Tonghan Wang and others},
  title = {{Time to Ground: Can GUI Grounding Match Human Efficiency?}},
  year = {2026},
  howpublished = {\href{https://arxiv.org/abs/2611.41659}{arXiv:2611.41659}},
  eprint = {2611.41659},
  archivePrefix = {arXiv},
  primaryClass = {cs.CV},
  url = {https://arxiv.org/abs/2611.41659}
}

@misc{osworld,
  author = {Tianbao Xie and Danyang Zhang and Jixuan Chen and others},
  title = {{OSWorld: Benchmarking Multimodal Agents for Open-Ended Tasks in Real Computer Environments}},
  year = {2024},
  howpublished = {\href{https://arxiv.org/abs/2404.07972}{arXiv:2404.07972}},
  eprint = {2404.07972},
  archivePrefix = {arXiv},
  primaryClass = {cs.AI},
  url = {https://arxiv.org/abs/2404.07972}
}

@misc{ariaui,
  author = {Yuhao Yang and Yue Wang and Dongxu Li and others},
  title = {{Aria-UI: Visual Grounding for GUI Instructions}},
  year = {2025},
  howpublished = {\href{https://arxiv.org/abs/2412.16256}{arXiv:2412.16256}},
  eprint = {2412.16256},
  archivePrefix = {arXiv},
  primaryClass = {cs.HC},
  url = {https://arxiv.org/abs/2412.16256}
}

@misc{history,
  author = {Ziwei Wang and Leyang Yang and Xiaoxuan Tang and others},
  title = {{History-Aware Reasoning for GUI Agents}},
  year = {2025},
  howpublished = {\href{https://arxiv.org/abs/2511.09127}{arXiv:2511.09127}},
  eprint = {2511.09127},
  archivePrefix = {arXiv},
  primaryClass = {cs.AI},
  url = {https://arxiv.org/abs/2511.09127}
}

@misc{memento,
  author = {Ziyun Zeng and Hang Hua and Bocheng Zou and Mu Cai and Rogerio Feris and Jiebo Luo},
  title = {{MementoGUI: Learning Agentic Multimodal Memory Control for Long-Horizon GUI Agents}},
  year = {2026},
  howpublished = {\href{https://arxiv.org/abs/2605.18652}{arXiv:2605.18652}},
  eprint = {2605.18652},
  archivePrefix = {arXiv},
  primaryClass = {cs.CV},
  url = {https://arxiv.org/abs/2605.18652}
}

@misc{dynamicgui,
  author = {Enqi Liu and Liyuan Pan and Zhi Gao and others},
  title = {{Benchmarking and Improving GUI Agents in High-Dynamic Environments}},
  year = {2026},
  howpublished = {\href{https://arxiv.org/abs/2604.25380}{arXiv:2604.25380}},
  eprint = {2604.25380},
  archivePrefix = {arXiv},
  primaryClass = {cs.CV},
  url = {https://arxiv.org/abs/2604.25380}
}

@misc{nightwatch,
  author = {Jiaqi Su and Jie-Jing Shao and Yichen Liu and Long-Kai Huang and Haiyan Yin},
  title = {{Don't Sleep, Keep Watch: Proactive Perception for Computer-Use Agents}},
  year = {2026},
  howpublished = {\href{https://arxiv.org/abs/2611.28947}{arXiv:2611.28947}},
  eprint = {2611.28947},
  archivePrefix = {arXiv},
  primaryClass = {cs.CL},
  url = {https://arxiv.org/abs/2611.28947}
}

@misc{stale,
  author = {Vasundra Srinivasan},
  title = {{What Does ``Now'' Mean to Your Computer-Use Agent? Stale Screenshots, Page Loads, and Which Check to Run Before a Click}},
  year = {2026},
  howpublished = {\href{https://arxiv.org/abs/2610.39282}{arXiv:2610.39282}},
  eprint = {2610.39282},
  archivePrefix = {arXiv},
  primaryClass = {cs.AI},
  url = {https://arxiv.org/abs/2610.39282}
}

@misc{agentS,
  author = {Saaket Agashe and Kyle Wong and Vincent Tu and Jiachen Yang and Ang Li and Xin Eric Wang},
  title = {{Agent S2: A Compositional Generalist-Specialist Framework for Computer Use Agents}},
  year = {2025},
  howpublished = {\href{https://arxiv.org/abs/2504.00906}{arXiv:2504.00906}},
  eprint = {2504.00906},
  archivePrefix = {arXiv},
  primaryClass = {cs.AI},
  url = {https://arxiv.org/abs/2504.00906}
}

@misc{position,
  author = {Xinyu Tian and Shu Zou and Zhaoyuan Yang and Jing Zhang},
  title = {{Identifying and Mitigating Position Bias of Multi-image Vision-Language Models}},
  year = {2025},
  howpublished = {\href{https://arxiv.org/abs/2503.13792}{arXiv:2503.13792}},
  eprint = {2503.13792},
  archivePrefix = {arXiv},
  primaryClass = {cs.CV},
  url = {https://arxiv.org/abs/2503.13792}
}

@misc{qwen3vl,
  author = {Shuai Bai and Yuxuan Cai and Ruizhe Chen and others},
  title = {{Qwen3-VL Technical Report}},
  year = {2025},
  howpublished = {\href{https://arxiv.org/abs/2511.21631}{arXiv:2511.21631}},
  eprint = {2511.21631},
  archivePrefix = {arXiv},
  primaryClass = {cs.CV},
  url = {https://arxiv.org/abs/2511.21631}
}

@misc{qwen25vl,
  author = {Shuai Bai and Keqin Chen and Xuejing Liu and others},
  title = {{Qwen2.5-VL Technical Report}},
  year = {2025},
  howpublished = {\href{https://arxiv.org/abs/2502.13923}{arXiv:2502.13923}},
  eprint = {2502.13923},
  archivePrefix = {arXiv},
  primaryClass = {cs.CV},
  url = {https://arxiv.org/abs/2502.13923}
}

@misc{owl,
  author = {Haiyang Xu and Xi Zhang and Haowei Liu and others},
  title = {{Mobile-Agent-v3.5: Multi-platform Fundamental GUI Agents}},
  year = {2026},
  howpublished = {\href{https://arxiv.org/abs/2602.16855}{arXiv:2602.16855}},
  eprint = {2602.16855},
  archivePrefix = {arXiv},
  primaryClass = {cs.AI},
  url = {https://arxiv.org/abs/2602.16855}
}

@misc{uitars,
  author = {Yujia Qin and Yining Ye and Junjie Fang and others},
  title = {{UI-TARS: Pioneering Automated GUI Interaction with Native Agents}},
  year = {2025},
  howpublished = {\href{https://arxiv.org/abs/2501.12326}{arXiv:2501.12326}},
  eprint = {2501.12326},
  archivePrefix = {arXiv},
  primaryClass = {cs.AI},
  url = {https://arxiv.org/abs/2501.12326}
}

@misc{moss,
  author = {Pengyu Wang and Chenkun Tan and Shaojun Zhou and others},
  title = {{MOSS-VL Technical Report}},
  year = {2026},
  howpublished = {\href{https://arxiv.org/abs/2608.15045}{arXiv:2608.15045}},
  eprint = {2608.15045},
  archivePrefix = {arXiv},
  primaryClass = {cs.CV},
  url = {https://arxiv.org/abs/2608.15045}
}

@misc{molmo2,
  author = {Christopher Clark and Jieyu Zhang and Zixian Ma and others},
  title = {{Molmo2: Open Weights and Data for Vision-Language Models with Video Understanding and Grounding}},
  year = {2026},
  howpublished = {\href{https://arxiv.org/abs/2601.10611}{arXiv:2601.10611}},
  eprint = {2601.10611},
  archivePrefix = {arXiv},
  primaryClass = {cs.CV},
  url = {https://arxiv.org/abs/2601.10611}
}

@misc{kimi,
  author = {{Kimi Team} and Angang Du and Bohong Yin and others},
  title = {{Kimi-VL Technical Report}},
  year = {2025},
  howpublished = {\href{https://arxiv.org/abs/2504.07491}{arXiv:2504.07491}},
  eprint = {2504.07491},
  archivePrefix = {arXiv},
  primaryClass = {cs.CV},
  url = {https://arxiv.org/abs/2504.07491}
}

@misc{internvl,
  author = {Jinguo Zhu and Weiyun Wang and Zhe Chen and others},
  title = {{InternVL3: Exploring Advanced Training and Test-Time Recipes for Open-Source Multimodal Models}},
  year = {2025},
  howpublished = {\href{https://arxiv.org/abs/2504.10479}{arXiv:2504.10479}},
  eprint = {2504.10479},
  archivePrefix = {arXiv},
  primaryClass = {cs.CV},
  url = {https://arxiv.org/abs/2504.10479}
}

@misc{minicpm,
  author = {Junbo Cui and Bokai Xu and Chongyi Wang and others},
  title = {{MiniCPM-o 4.5: Towards Real-Time Full-Duplex Omni-Modal Interaction}},
  year = {2026},
  howpublished = {\href{https://arxiv.org/abs/2604.27393}{arXiv:2604.27393}},
  eprint = {2604.27393},
  archivePrefix = {arXiv},
  primaryClass = {cs.CL},
  url = {https://arxiv.org/abs/2604.27393}
}

@misc{igg,
  author = {Kyeongseon Kim and Jiyeon Son and Tae-Hyun Oh},
  title = {{IGG: A Benchmark for Interactive GUI Grounding under Visibility Constraints}},
  year = {2026},
  howpublished = {\href{https://arxiv.org/abs/2610.32536}{arXiv:2610.32536}},
  eprint = {2610.32536},
  archivePrefix = {arXiv},
  primaryClass = {cs.AI},
  url = {https://arxiv.org/abs/2610.32536}
}

@misc{uitars15,
  author = {{ByteDance-Seed}},
  title = {{UI-TARS-1.5-7B}},
  year = {2025},
  howpublished = {\href{https://huggingface.co/ByteDance-Seed/UI-TARS-1.5-7B}{Hugging Face model card}},
  url = {https://huggingface.co/ByteDance-Seed/UI-TARS-1.5-7B}
}

@misc{qwen35,
  author = {{Qwen}},
  title = {{Qwen3.5-397B-A17B}},
  year = {2026},
  howpublished = {\href{https://huggingface.co/Qwen/Qwen3.5-397B-A17B}{Hugging Face model card}},
  url = {https://huggingface.co/Qwen/Qwen3.5-397B-A17B}
}

@misc{astra,
  author = {{OpenAI}},
  title = {{Introducing GPT-6.3 Astra}},
  year = {2026},
  howpublished = {\href{https://openai.com/index/introducing-gpt-6-3-astra/}{OpenAI}},
  url = {https://openai.com/index/introducing-gpt-6-3-astra/}
}

@misc{carbon,
  author = {Koray Kavukcuoglu},
  title = {{Gemini 4 Carbon: our next frontier model}},
  year = {2026},
  howpublished = {\href{https://blog.google/innovation-and-ai/models-and-research/gemini-models/introducing-gemini-4-carbon/}{Google}},
  url = {https://blog.google/innovation-and-ai/models-and-research/gemini-models/introducing-gemini-4-carbon/}
}

@misc{fable,
  author = {{Anthropic}},
  title = {{Introducing Claude Fable 5.2 and Claude Mythos 5.2}},
  year = {2026},
  howpublished = {\href{https://www.anthropic.com/claude-fable-and-mythos-5-2}{Anthropic}},
  url = {https://www.anthropic.com/claude-fable-and-mythos-5-2}
}

@misc{luna,
  author = {{OpenAI}},
  title = {{Introducing GPT-6 Sol and Luna}},
  year = {2026},
  howpublished = {\href{https://openai.com/index/introducing-gpt-6-sol-and-luna/}{OpenAI}},
  url = {https://openai.com/index/introducing-gpt-6-sol-and-luna/}
}

@misc{flash,
  author = {Tulsee Doshi and Raluca Ada Popa},
  title = {{Introducing Gemini 3.8 Flash and 3.8 Flash Cyber}},
  year = {2026},
  howpublished = {\href{https://blog.google/innovation-and-ai/models-and-research/gemini-models/3-8-flash-and-3-8-flash-cyber/}{Google}},
  url = {https://blog.google/innovation-and-ai/models-and-research/gemini-models/3-8-flash-and-3-8-flash-cyber/}
}

@misc{haiku,
  author = {{Anthropic}},
  title = {{Introducing Claude Haiku 5.5}},
  year = {2026},
  howpublished = {\href{https://www.anthropic.com/claude-haiku-5-5}{Anthropic}},
  url = {https://www.anthropic.com/claude-haiku-5-5}
}

@inproceedings{screenspotpro,
  author = {Kaixin Li and Ziyang Meng and Hongzhan Lin and Ziyang Luo and Yuchen Tian and Jing Ma and Zhiyong Huang and Tat-Seng Chua},
  title = {{ScreenSpot-Pro: GUI Grounding for Professional High-Resolution Computer Use}},
  booktitle = {Proceedings of the 33rd ACM International Conference on Multimedia (ACM MM)},
  pages = {8778--8786},
  year = {2025},
  doi = {10.1145/3746027.3755688},
  eprint = {2504.07981},
  archivePrefix = {arXiv},
  url = {https://arxiv.org/abs/2504.07981}
}

@inproceedings{osatlas,
  author = {Zhiyong Wu and Zhenyu Wu and Fangzhi Xu and Yian Wang and Qiushi Sun and Chengyou Jia and Kanzhi Cheng and Zichen Ding and Liheng Chen and Paul Pu Liang and Yu Qiao},
  title = {{OS-ATLAS: A Foundation Action Model for Generalist GUI Agents}},
  booktitle = {International Conference on Learning Representations (ICLR)},
  year = {2025},
  eprint = {2410.23218},
  archivePrefix = {arXiv},
  url = {https://arxiv.org/abs/2410.23218}
}

@inproceedings{uground,
  author = {Boyu Gou and Ruohan Wang and Boyuan Zheng and Yanan Xie and Cheng Chang and Yiheng Shu and Huan Sun and Yu Su},
  title = {{Navigating the Digital World as Humans Do: Universal Visual Grounding for GUI Agents}},
  booktitle = {International Conference on Learning Representations (ICLR)},
  year = {2025},
  eprint = {2410.05243},
  archivePrefix = {arXiv},
  url = {https://arxiv.org/abs/2410.05243}
}

@inproceedings{androidworld,
  author = {Christopher Rawles and Sarah Clinckemaillie and Yifan Chang and Jonathan Waltz and Gabrielle Lau and Marybeth Fair and Alice Li and William Bishop and Wei Li and Folawiyo Campbell-Ajala and Daniel Toyama and Robert Berry and Divya Tyamagundlu and Timothy Lillicrap and Oriana Riva},
  title = {{AndroidWorld: A Dynamic Benchmarking Environment for Autonomous Agents}},
  booktitle = {International Conference on Learning Representations (ICLR)},
  year = {2025},
  eprint = {2405.14573},
  archivePrefix = {arXiv},
  url = {https://arxiv.org/abs/2405.14573}
}

@inproceedings{visualwebarena,
  author = {Jing Yu Koh and Robert Lo and Lawrence Jang and Vikram Duvvur and Ming Lim and Po-Yu Huang and Graham Neubig and Shuyan Zhou and Russ Salakhutdinov and Daniel Fried},
  title = {{VisualWebArena: Evaluating Multimodal Agents on Realistic Visual Web Tasks}},
  booktitle = {Proceedings of the 62nd Annual Meeting of the Association for Computational Linguistics (ACL)},
  pages = {881--905},
  year = {2024},
  doi = {10.18653/v1/2024.acl-long.50},
  eprint = {2401.13649},
  archivePrefix = {arXiv},
  url = {https://aclanthology.org/2024.acl-long.50/}
}

@inproceedings{mind2web,
  author = {Xiang Deng and Yu Gu and Boyuan Zheng and Shijie Chen and Sam Stevens and Boshi Wang and Huan Sun and Yu Su},
  title = {{Mind2Web: Towards a Generalist Agent for the Web}},
  booktitle = {Advances in Neural Information Processing Systems (NeurIPS)},
  volume = {36},
  pages = {28091--28114},
  year = {2023},
  eprint = {2306.06070},
  archivePrefix = {arXiv},
  url = {https://arxiv.org/abs/2306.06070}
}

@inproceedings{showui,
  author = {Kevin Qinghong Lin and Linjie Li and Difei Gao and Zhengyuan Yang and Shiwei Wu and Zechen Bai and Stan Weixian Lei and Lijuan Wang and Mike Zheng Shou},
  title = {{ShowUI: One Vision-Language-Action Model for GUI Visual Agent}},
  booktitle = {Proceedings of the IEEE/CVF Conference on Computer Vision and Pattern Recognition (CVPR)},
  pages = {19498--19508},
  year = {2025},
  doi = {10.1109/CVPR52734.2025.01816},
  eprint = {2411.17465},
  archivePrefix = {arXiv},
  url = {https://arxiv.org/abs/2411.17465}
}

@inproceedings{aguvis,
  author = {Yiheng Xu and Zekun Wang and Junli Wang and Dunjie Lu and Tianbao Xie and Amrita Saha and Doyen Sahoo and Tao Yu and Caiming Xiong},
  title = {{Aguvis: Unified Pure Vision Agents for Autonomous GUI Interaction}},
  booktitle = {Proceedings of the 42nd International Conference on Machine Learning (ICML)},
  series = {PMLR},
  volume = {267},
  pages = {69772--69805},
  year = {2025},
  eprint = {2412.04454},
  archivePrefix = {arXiv},
  url = {https://proceedings.mlr.press/v267/xu25ae.html}
}

@inproceedings{cogagent,
  author = {Wenyi Hong and Weihan Wang and Qingsong Lv and Jiazheng Xu and Wenmeng Yu and Junhui Ji and Yan Wang and Zihan Wang and Yuxiao Dong and Ming Ding and Jie Tang},
  title = {{CogAgent: A Visual Language Model for GUI Agents}},
  booktitle = {Proceedings of the IEEE/CVF Conference on Computer Vision and Pattern Recognition (CVPR)},
  pages = {14281--14290},
  year = {2024},
  doi = {10.1109/CVPR52733.2024.01354},
  eprint = {2312.08914},
  archivePrefix = {arXiv},
  url = {https://arxiv.org/abs/2312.08914}
}

@misc{omniparser,
  author = {Yadong Lu and Jianwei Yang and Yelong Shen and Ahmed Awadallah},
  title = {{OmniParser for Pure Vision Based GUI Agent}},
  year = {2024},
  howpublished = {\href{https://arxiv.org/abs/2408.00203}{arXiv:2408.00203}},
  eprint = {2408.00203},
  archivePrefix = {arXiv},
  primaryClass = {cs.CV},
  url = {https://arxiv.org/abs/2408.00203}
}

@inproceedings{videollmonline,
  author = {Joya Chen and Zhaoyang Lv and Shiwei Wu and Kevin Qinghong Lin and Chenan Song and Difei Gao and Jia-Wei Liu and Ziteng Gao and Dongxing Mao and Mike Zheng Shou},
  title = {{VideoLLM-online: Online Video Large Language Model for Streaming Video}},
  booktitle = {Proceedings of the IEEE/CVF Conference on Computer Vision and Pattern Recognition (CVPR)},
  pages = {18407--18418},
  year = {2024},
  doi = {10.1109/CVPR52733.2024.01742},
  eprint = {2406.11816},
  archivePrefix = {arXiv},
  url = {https://arxiv.org/abs/2406.11816}
}

@inproceedings{flashvstream,
  author = {Haoji Zhang and Yiqin Wang and Yansong Tang and Yong Liu and Jiashi Feng and Xiaojie Jin},
  title = {{Flash-VStream: Efficient Real-Time Understanding for Long Video Streams}},
  booktitle = {Proceedings of the IEEE/CVF International Conference on Computer Vision (ICCV)},
  pages = {21059--21069},
  year = {2025},
  doi = {10.1109/ICCV51701.2025.01957},
  eprint = {2506.23825},
  archivePrefix = {arXiv},
  url = {https://arxiv.org/abs/2506.23825}
}

@inproceedings{livecc,
  author = {Joya Chen and Ziyun Zeng and Yiqi Lin and Wei Li and Zejun Ma and Mike Zheng Shou},
  title = {{LiveCC: Learning Video LLM with Streaming Speech Transcription at Scale}},
  booktitle = {Proceedings of the IEEE/CVF Conference on Computer Vision and Pattern Recognition (CVPR)},
  pages = {29083--29095},
  year = {2025},
  doi = {10.1109/CVPR52734.2025.02708},
  eprint = {2504.16030},
  archivePrefix = {arXiv},
  url = {https://arxiv.org/abs/2504.16030}
}

@inproceedings{rekv,
  author = {Shangzhe Di and Zhelun Yu and Guanghao Zhang and Haoyuan Li and Tao Zhong and Hao Cheng and Bolin Li and Wanggui He and Fangxun Shu and Hao Jiang},
  title = {{Streaming Video Question-Answering with In-context Video KV-Cache Retrieval}},
  booktitle = {International Conference on Learning Representations (ICLR)},
  year = {2025},
  eprint = {2503.00540},
  archivePrefix = {arXiv},
  url = {https://arxiv.org/abs/2503.00540}
}

@inproceedings{dispider,
  author = {Rui Qian and Shuangrui Ding and Xiaoyi Dong and Pan Zhang and Yuhang Zang and Yuhang Cao and Dahua Lin and Jiaqi Wang},
  title = {{Dispider: Enabling Video LLMs with Active Real-Time Interaction via Disentangled Perception, Decision, and Reaction}},
  booktitle = {Proceedings of the IEEE/CVF Conference on Computer Vision and Pattern Recognition (CVPR)},
  pages = {24045--24055},
  year = {2025},
  doi = {10.1109/CVPR52734.2025.02239},
  eprint = {2501.03218},
  archivePrefix = {arXiv},
  url = {https://arxiv.org/abs/2501.03218}
}

@inproceedings{streamingvlm,
  author = {Ruyi Xu and Guangxuan Xiao and Yukang Chen and Liuning He and Yao Lu and Song Han},
  title = {{StreamingVLM: Real-Time Understanding for Infinite Video Streams}},
  booktitle = {International Conference on Learning Representations (ICLR)},
  year = {2026},
  eprint = {2510.09608},
  archivePrefix = {arXiv},
  url = {https://arxiv.org/abs/2510.09608}
}

@article{lostinmiddle,
  author = {Nelson F. Liu and Kevin Lin and John Hewitt and Ashwin Paranjape and Michele Bevilacqua and Fabio Petroni and Percy Liang},
  title = {{Lost in the Middle: How Language Models Use Long Contexts}},
  journal = {Transactions of the Association for Computational Linguistics},
  volume = {12},
  pages = {157--173},
  year = {2024},
  doi = {10.1162/tacl_a_00638},
  eprint = {2307.03172},
  archivePrefix = {arXiv},
  url = {https://aclanthology.org/2024.tacl-1.9/}
}

@inproceedings{streamingllm,
  author = {Guangxuan Xiao and Yuandong Tian and Beidi Chen and Song Han and Mike Lewis},
  title = {{Efficient Streaming Language Models with Attention Sinks}},
  booktitle = {International Conference on Learning Representations (ICLR)},
  year = {2024},
  eprint = {2309.17453},
  archivePrefix = {arXiv},
  url = {https://arxiv.org/abs/2309.17453}
}

@inproceedings{visualhaystacks,
  author = {Tsung-Han Wu and Giscard Biamby and Jerome Quenum and Ritwik Gupta and Joseph E. Gonzalez and Trevor Darrell and David M. Chan},
  title = {{Visual Haystacks: A Vision-Centric Needle-In-A-Haystack Benchmark}},
  booktitle = {International Conference on Learning Representations (ICLR)},
  year = {2025},
  eprint = {2407.13766},
  archivePrefix = {arXiv},
  url = {https://arxiv.org/abs/2407.13766}
}

@inproceedings{locovqa,
  author = {Aditya Sharma and Michael Saxon and William Yang Wang},
  title = {{Losing Visual Needles in Image Haystacks: Vision Language Models are Easily Distracted in Short and Long Contexts}},
  booktitle = {Findings of the Association for Computational Linguistics: EMNLP 2024},
  pages = {5429--5451},
  year = {2024},
  doi = {10.18653/v1/2024.findings-emnlp.312},
  eprint = {2406.16851},
  archivePrefix = {arXiv},
  url = {https://aclanthology.org/2024.findings-emnlp.312/}
}

@inproceedings{milebench,
  author = {Dingjie Song and Shunian Chen and Guiming Hardy Chen and Fei Yu and Xiang Wan and Benyou Wang},
  title = {{MileBench: Benchmarking MLLMs in Long Context}},
  booktitle = {First Annual Conference on Language Modeling (COLM)},
  pages = {3650--3680},
  year = {2024},
  doi = {10.52202/087200-0149},
  eprint = {2404.18532},
  archivePrefix = {arXiv},
  url = {https://arxiv.org/abs/2404.18532}
}

@inproceedings{muirbench,
  author = {Fei Wang and Xingyu Fu and James Y. Huang and Zekun Li and Qin Liu and Xiaogeng Liu and Mingyu Derek Ma and Nan Xu and Wenxuan Zhou and Kai Zhang and Tianyi Yan and Wenjie Mo and Hsiang-Hui Liu and Pan Lu and Chunyuan Li and Chaowei Xiao and Kai-Wei Chang and Dan Roth and Sheng Zhang and Hoifung Poon and Muhao Chen},
  title = {{MuirBench: A Comprehensive Benchmark for Robust Multi-image Understanding}},
  booktitle = {International Conference on Learning Representations (ICLR)},
  year = {2025},
  eprint = {2406.09411},
  archivePrefix = {arXiv},
  url = {https://arxiv.org/abs/2406.09411}
}

@inproceedings{rome,
  author = {Kevin Meng and David Bau and Alex Andonian and Yonatan Belinkov},
  title = {{Locating and Editing Factual Associations in GPT}},
  booktitle = {Advances in Neural Information Processing Systems (NeurIPS)},
  volume = {35},
  pages = {17359--17372},
  year = {2022},
  eprint = {2202.05262},
  archivePrefix = {arXiv},
  url = {https://arxiv.org/abs/2202.05262}
}

@inproceedings{activationpatching,
  author = {Fred Zhang and Neel Nanda},
  title = {{Towards Best Practices of Activation Patching in Language Models: Metrics and Methods}},
  booktitle = {International Conference on Learning Representations (ICLR)},
  year = {2024},
  eprint = {2309.16042},
  archivePrefix = {arXiv},
  url = {https://arxiv.org/abs/2309.16042}
}

@inproceedings{fastv,
  author = {Liang Chen and Haozhe Zhao and Tianyu Liu and Shuai Bai and Junyang Lin and Chang Zhou and Baobao Chang},
  title = {{An Image is Worth 1/2 Tokens After Layer 2: Plug-and-Play Inference Acceleration for Large Vision-Language Models}},
  booktitle = {Proceedings of the European Conference on Computer Vision (ECCV)},
  pages = {19--35},
  year = {2024},
  doi = {10.1007/978-3-031-73004-7_2},
  eprint = {2403.06764},
  archivePrefix = {arXiv},
  url = {https://arxiv.org/abs/2403.06764}
}

@inproceedings{vlcache,
  author = {Dezhan Tu and Danylo Vashchilenko and Yuzhe Lu and Panpan Xu},
  title = {{VL-Cache: Sparsity and Modality-Aware KV Cache Compression for Vision-Language Model Inference Acceleration}},
  booktitle = {International Conference on Learning Representations (ICLR)},
  year = {2025},
  eprint = {2410.23317},
  archivePrefix = {arXiv},
  url = {https://arxiv.org/abs/2410.23317}
}

@inproceedings{visualattentionsink,
  author = {Seil Kang and Jinyeong Kim and Junhyeok Kim and Seong Jae Hwang},
  title = {{See What You Are Told: Visual Attention Sink in Large Multimodal Models}},
  booktitle = {International Conference on Learning Representations (ICLR)},
  year = {2025},
  eprint = {2503.03321},
  archivePrefix = {arXiv},
  url = {https://arxiv.org/abs/2503.03321}
}

@inproceedings{localizationheads,
  author = {Seil Kang and Jinyeong Kim and Junhyeok Kim and Seong Jae Hwang},
  title = {{Your Large Vision-Language Model Only Needs A Few Attention Heads For Visual Grounding}},
  booktitle = {Proceedings of the IEEE/CVF Conference on Computer Vision and Pattern Recognition (CVPR)},
  pages = {9339--9350},
  year = {2025},
  doi = {10.1109/CVPR52734.2025.00872},
  eprint = {2503.06287},
  archivePrefix = {arXiv},
  url = {https://arxiv.org/abs/2503.06287}
}
